\documentclass[letterpaper, 10 pt, conference]{ieeeconf}
\IEEEoverridecommandlockouts
\usepackage{iftex}
\ifXeTeX\usepackage[T1]{fontenc}\fi 
\usepackage{cite}
\usepackage{amsmath,amssymb}
\usepackage{graphicx}
\usepackage{booktabs}
\usepackage{threeparttable}
\usepackage{xcolor}
\usepackage{xcolor}
\usepackage[hidelinks]{hyperref}

\title{\LARGE \bf SeeingTouch: Grounding Touch in Vision\\for Contact-Rich Manipulation}

\author{Anonymous Authors}

\author{
Zhiyuan Zhang$^{1}$,
Md Rakibul Islam Prince$^{1}$,
Katherine Pesetski$^{1}$,
Davood Soleymanzadeh$^{2}$, \\
Bihao Zhang$^{2}$,
Jiuzhou Lei$^{2}$,
Yicong Wang$^{1}$,
Parth Yadav$^{1}$,
Adyaa Khera$^{1}$,
Cyrus Chan$^{1}$, \\
Beiwen Li$^{3}$,
Xiao Liang$^{2}$,
Minghui Zheng$^{2}$,
and Yu She$^{1,\dagger}$%
\thanks{This work was partially supported by the
United States Department of Agriculture (USDA)
under Grant Nos. 2023-67021-39072 and
2024-67021-42878, and by the National Science
Foundation (NSF) under Grant Nos. 2423068
and 2520136. The authors also thank Daimon
Robotics for providing the DM-Tac W2M tactile
sensor used in the real-world experiments.}%
\thanks{$^{\dagger}$Corresponding author.}%
\thanks{$^{1}$Purdue University, West Lafayette,
IN 47907, USA
(e-mail: \{zhan5570, shey\}@purdue.edu);
$^{2}$Texas A\&M University, College Station,
TX 77843, USA;
$^{3}$University of Georgia, Athens,
GA 30602, USA.}%
}

\begin{document}

\maketitle
\thispagestyle{empty}
\pagestyle{empty}

\begin{abstract}
Tactile sensing is crucial for contact-rich manipulation, yet conventional approaches rely on dedicated tactile encoders and explicit visuotactile fusion, often coupling policies to sensor-specific representations. We introduce \textit{SeeingTouch}, a tactile-to-visual grounding framework that makes touch directly observable in the robot's visual environment. SeeingTouch converts heterogeneous tactile measurements into a canonical contact representation and renders them on a physical RGB display mounted on the gripper, allowing a vision-based policy to perceive touch through its cameras without dedicated tactile encoders or fusion modules. To encourage contact-aware visual representations, we further introduce action-conditioned predictive learning with tactile supervision, used exclusively during training without additional inference overhead. Across 1,400 real-world trials, SeeingTouch achieves 52.5\% average success on six contact-rich tasks, increasing to 68.3\% with predictive learning, compared with 49.2\% for the strongest pretrained tactile-encoder baseline, while deploying only 14.9M versus 102.6M parameters. On two unseen tactile sensors, SeeingTouch-WAM achieves 65.0\% average success without policy fine-tuning, compared with 7.5–21.3\% for tactile-encoder baselines. These results highlight physical tactile-to-visual grounding as a lightweight and transferable alternative to conventional visuotactile fusion.

\par\smallskip
\noindent
\textbf{Project website: }
\href{https://seeingtouch.github.io/}{%
  \textcolor{blue!65!black}{seeingtouch.github.io}%
}
\end{abstract}
\vspace{3pt}

\section{Introduction}
\label{sec:intro}

\begin{figure}[t]
\centering
\includegraphics[width=\columnwidth]{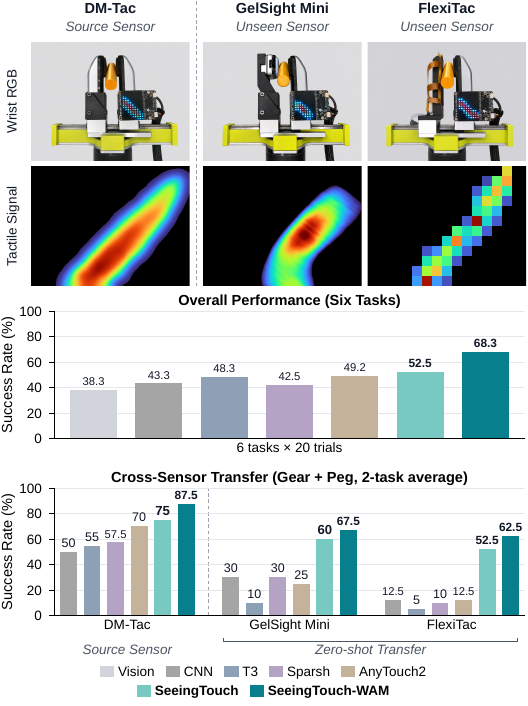}
\caption{
\textbf{SeeingTouch grounds tactile feedback in vision.}
Heterogeneous tactile signals are mapped to a shared
contact representation and displayed on a gripper-mounted
RGB LED matrix observed by the robot's cameras.
Middle: six-task manipulation success (840 trials).
Bottom: Gear and Peg success across the training sensor
(DM-Tac) and two unseen sensors (GelSight Mini and
FlexiTac), without policy fine-tuning.}
\label{fig:teaser}
\end{figure}

Contact-rich manipulation depends on information that cameras capture poorly, because the contact region is usually
occluded by the gripper and the object. Tactile sensors measure it directly~\cite{yuan2017gelsight,lambeta2020digit,wardcherrier2018tactip}, and learned policies that use touch improve on
contact-rich tasks~\cite{lee2019making,li2022seehearfeel,huang2024vitac,xue2025rdp,zhang2026contactworld,zhang2026imagining}.

The prevailing design fuses the features of a dedicated tactile encoder with
vision~\cite{li2022seehearfeel,chen2022vtt,huang2024vitac,funk2026matchlighting}, which ties the policy to the signal
format of one sensor and has motivated tactile foundation models that span many
sensors~\cite{zhao2024t3,higuera2024sparsh,feng2025anytouch,feng2026anytouch2,yang2024unitouch}; point-cloud methods
instead fuse touch and vision in a shared 3D space using depth and registered sensor
poses~\cite{huang2024vitac,yuan2024synesthesia}.

We study a different question: \emph{can grounding tactile information in vision provide an effective and transferable
alternative to dedicated tactile representation learning?} SeeingTouch renders tactile signals on a small physical RGB
LED matrix on the gripper, inside the cameras' view (Fig.~\ref{fig:teaser}), so a vision-based policy perceives touch
through its visual pathway, without a tactile encoder or fusion module at deployment. Because the display shows a
canonical contact representation, different sensors can drive it after a sensor-specific adaptation, without changing
the policy.
While the physical display makes tactile information accessible to the visual policy, learning contact-aware representations from RGB observations remains challenging. We therefore introduce action-conditioned predictive learning with tactile supervision. During training, a latent world model predicts future visual features conditioned on demonstrated actions, while alignment with a frozen tactile autoencoder encourages the visual encoder to capture contact-relevant information. Both auxiliary modules are removed at inference, leaving the original vision-based policy unchanged.


We ask whether robots can learn to see touch, whether grounding touch in vision improves contact-rich manipulation,
and whether it supports cross-sensor generalization (Sec.~\ref{sec:results}). Across 1{,}400 real-world trials,
tactile-to-visual grounding proves \emph{effective} (68.3\% vs.\ 49.2\% average success), \emph{parameter-efficient}
(14.9M vs.\ 102.6M deployed parameters) and \emph{transferable} (65.0\% vs.\ 7.5--21.3\% on unseen sensors).
Our contributions are:
\begin{itemize}
\item \textbf{Physical tactile-to-visual grounding:} a shared physical display that conveys heterogeneous tactile
measurements through ordinary RGB observations, without a tactile encoder at deployment;
\item \textbf{Contact-aware predictive learning:}
an action-\hspace{0pt}conditioned world model that leverages
training-time tactile supervision to encourage
contact-aware visual representations and improve
real-world manipulation, without additional
inference-time modules;
\item \textbf{Comprehensive real-world evaluation:}
extensive validation across six contact-rich manipulation tasks, supported by representation analyses, controlled comparisons, and zero-shot transfer to two unseen tactile sensors (GelSight Mini and FlexiTac).
\end{itemize}

\section{Related Work}
\label{sec:related}

\textbf{Vision--tactile manipulation and representation.}
Vision-based tactile sensors, including
GelSight~\cite{yuan2017gelsight},
DIGIT~\cite{lambeta2020digit}, and
TacTip~\cite{wardcherrier2018tactip}, capture
deformation through internal cameras, while
resistive sensors such as
FlexiTac~\cite{huang2026flexitac} measure
contact through discrete taxels.
Existing manipulation policies typically combine
vision and touch using dedicated tactile encoders
and multimodal fusion~\cite{lee2019making,
li2022seehearfeel,chen2022vtt,funk2026matchlighting},
or specialized tactile control
architectures~\cite{xue2025rdp}.
To improve cross-sensor transfer, tactile foundation
models learn reusable representations. T3~\cite{zhao2024t3}
uses sensor-specific encoders with a shared trunk,
Sparsh~\cite{higuera2024sparsh} learns self-supervised
features, while AnyTouch~\cite{feng2025anytouch}
and AnyTouch~2~\cite{feng2026anytouch2} learn
unified tactile representations across sensors.
Despite these advances, tactile information
generally enters the policy through a separate
learned representation.
SeeingTouch instead establishes a shared visual
interface for heterogeneous tactile sensors,
allowing an ordinary RGB policy to perceive
contact without a dedicated tactile encoder.

\textbf{Visual grounding of touch.}
An alternative to feature-level fusion is to
represent tactile information within the robot's
visual observations.
3D-ViTac~\cite{huang2024vitac} and Robot
Synesthesia~\cite{yuan2024synesthesia} integrate
tactile measurements into spatial point-cloud
representations using known sensor poses.
Sensory substitution~\cite{bachyrita1969vision}
provides a broader foundation for conveying
information through another modality.
More recently, AimBot~\cite{dai2025aimbot}
augments camera images with end-effector cues,
while Visible Touch~\cite{dogan2026visibletouch}
renders contact information into RGB images
through kinematic projection and camera
calibration.
SeeingTouch follows a different approach:
rather than digitally projecting tactile cues
into images or 3D point clouds, it renders
contact on a physical RGB display attached
to the gripper.
The robot's cameras directly observe the
display as part of the scene, naturally capturing
its viewpoint, scale, and occlusion without
explicit image-space projection or
camera-to-tactile registration.
A canonical tactile-to-visual mapping further
allows the same visual policy to operate with
different tactile sensors.

\textbf{Predictive representation learning.}
Latent world models learn action-conditioned
dynamics for planning and control
~\cite{hafner2020dreamer,zhou2025dinowm},
while self-predictive learning with
EMA targets improves visual
representations~\cite{grill2020byol}.
Predictive visual representations have also
been explored for robot learning~\cite{zheng2025flare}.
Building on these ideas, SeeingTouch-WAM
introduces action-conditioned latent prediction
with tactile supervision.
By contrastively aligning~\cite{oord2018cpc} predicted future visual features
with representations from a frozen tactile
autoencoder, it encourages
the visual policy to capture contact-relevant
dynamics.
Unlike world models used for online planning,
WAM operates only during training, leaving
the deployed vision-based policy unchanged.

\section{Method}
\label{sec:method}

\begin{figure*}[t]
\centering
\includegraphics[width=\textwidth]{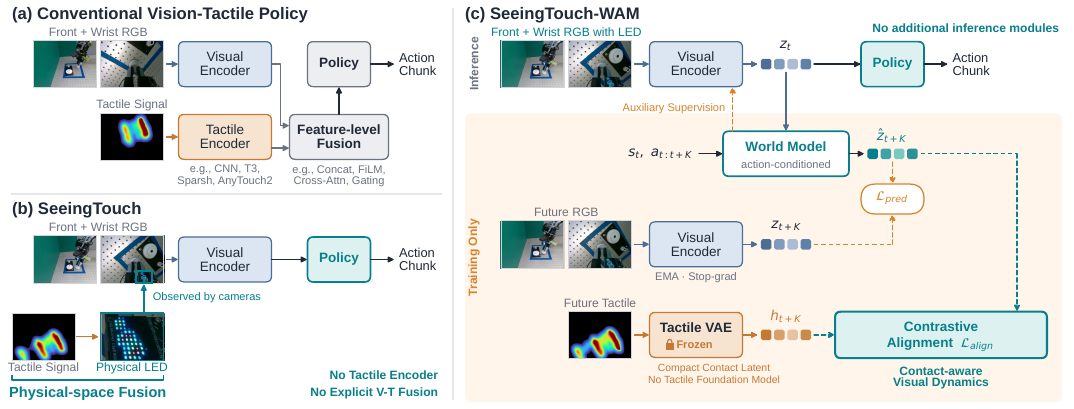}
\caption{
\textbf{Overview of SeeingTouch.}
(a) Conventional visuotactile policies fuse visual and
tactile features.
(b) SeeingTouch conveys touch through a physical LED
display observed by the cameras, without a dedicated
tactile encoder.
(c) SeeingTouch-WAM adds training-only predictive
supervision: future visual features are predicted from
actions and aligned with a frozen tactile VAE.
Only the vision-based policy is deployed.}
\label{fig:method}
\end{figure*}

Conventional vision--tactile policies fuse features from separate visual and tactile encoders (Fig.~\ref{fig:method}a). In contrast, SeeingTouch presents touch directly in the visual scene, enabling a vision-based policy without explicit visuotactile fusion (Fig.~\ref{fig:method}b). SeeingTouch-WAM further introduces training-only predictive supervision to encourage contact-aware visual representations, while preserving the same deployed policy (Fig.~\ref{fig:method}c).

\subsection{Physical Tactile-to-Visual Grounding}
\label{sec:led}

The central idea of SeeingTouch is to represent tactile feedback as part of the physical visual scene rather than as an additional policy input. As shown in Fig.~\ref{fig:method}b, heterogeneous tactile measurements are first mapped into a shared contact representation and then rendered on a gripper-mounted RGB LED display.

Let $T_t^s$ denote the measurement from tactile sensor $s$ at time $t$. A sensor-specific adapter $A_s$ maps the measurement to a canonical contact map $D_t=A_s(T_t^s)\in\mathbb{R}_{\geq 0}^{240\times320}$. The map follows the reference layout of DM-Tac, our training sensor, and provides a common representation across sensors rather than a calibrated physical quantity. In our implementation, DM-Tac directly provides deformation maps, GelSight Mini provides reconstructed surface height maps, and FlexiTac provides resistive taxel measurements.

A shared renderer $R$ converts the canonical map into RGB values for the physical display:
\begin{equation}
L_t=R(D_t)=R\big(A_s(T_t^s)\big)
\in\{0,\ldots,255\}^{9\times13\times3}.
\label{eq:led}
\end{equation}
The renderer spatially downsamples the contact map and applies a fixed, task-independent color mapping from blue to red, encoding contact magnitude and spatial distribution. Unlike per-frame normalization, the fixed mapping preserves a consistent visual interpretation across observations and sensors.

The resulting LED pattern is physically observed by the front and wrist cameras, incorporating its appearance, perspective, and occlusion into the RGB images. Unlike digital image-space projection, this interface requires no explicit camera-to-tactile registration to place the signal in the images. The same visual policy can operate with different tactile sensors by replacing only $A_s$, without policy fine-tuning or target-sensor demonstrations.

\subsection{Vision-Based Manipulation Policy}
\label{sec:policy}

SeeingTouch uses a vision-based imitation learning policy conditioned on front and wrist RGB images $I_t^f,I_t^w$ and robot state $s_t\in\mathbb{R}^7$. Both images are resized to $224\times224$ and encoded by a shared ImageNet-pretrained ResNet-18~\cite{he2016resnet}. Attention pooling reduces each camera's spatial features to 16 tokens, which are combined with a state token to form the policy conditioning $C_t$.

A four-layer Transformer~\cite{vaswani2017attention} predicts action chunks $A_t\in\mathbb{R}^{H\times7}$ using flow matching~\cite{lipman2023flow}, following the implementation of $\pi_0$~\cite{black2025pi0}:
\begin{equation}
\mathcal{L}_{\mathrm{FM}}
=\mathbb{E}_{\tau,\epsilon}
\left\|
v_\theta(x_\tau,\tau\mid C_t)
-(\epsilon-A_t)
\right\|^2,
\label{eq:fm}
\end{equation}
where $x_\tau=\tau\epsilon+(1-\tau)A_t$ interpolates between the action chunk and Gaussian noise. We use $H=50$ at 30\,Hz, execute the first 30 predicted actions before replanning, and generate actions with ten Euler integration steps.

\subsection{Contact-Aware Predictive Learning}
\label{sec:wam}

Although the physical display makes tactile information visually accessible, action supervision alone may not encourage the encoder to capture contact dynamics. We therefore introduce SeeingTouch-WAM, an action-conditioned latent world model that provides auxiliary supervision during training (Fig.~\ref{fig:method}c).

\textbf{Predicting future visual representations.}
As shown in Fig.~\ref{fig:method}c, an
action-conditioned predictor $W_\phi$ predicts
future visual features
$\hat z_{t+K}=W_\phi(z_t,s_t,a_{t:t+K})$
from the current representation, robot state,
and demonstrated actions.
With $K=15$ (0.5\,s), the prediction is
supervised by an exponential moving average
(EMA) target encoder $\bar f$:
\begin{equation}
\mathcal{L}_{\mathrm{pred}}
=\sum_c\frac{1}{49}\sum_j
\left[
1-\cos\left(
\hat z_{t+K}^{c,j},
\operatorname{sg}[\bar f(I_{t+K}^{c})]^j
\right)
\right].
\label{eq:pred}
\end{equation}
Here, $c\in\{f,w\}$ denotes the front and wrist
cameras, $j\in\{1,\ldots,49\}$ indexes spatial
locations in the $7\times7$ feature map, and
$\operatorname{sg}$ denotes stop-gradient.

\textbf{Tactile-guided latent alignment.}
To further ground the predicted visual dynamics in contact information, we introduce a frozen tactile variational autoencoder (VAE)~\cite{kingma2014vae}, pretrained on DM-Tac measurements. The VAE produces a compact latent $h_{t+K}$ representing future contact. The predicted wrist visual features and tactile latent are projected into a shared 128-dimensional embedding space and aligned through a symmetric contrastive objective~\cite{oord2018cpc}:
\begin{equation}
\mathcal{L}_{\mathrm{align}}
=-\frac{1}{2|\mathcal{B}|}
\sum_{i\in\mathcal{B}}
\left[
\log\frac{e^{S_{ii}}}
{\sum_{j\in\mathcal{N}_i}e^{S_{ij}}}
+
\log\frac{e^{S_{ii}}}
{\sum_{j\in\mathcal{N}_i}e^{S_{ji}}}
\right],
\label{eq:align}
\end{equation}
where $S_{ij}=\langle e_i^v,e_j^h\rangle/\kappa$ measures cross-modal similarity with temperature $\kappa=0.07$. The negative set $\mathcal{N}_i$ excludes temporally adjacent or highly similar tactile samples to reduce false negatives. An additional smooth-$\ell_1$ loss, $\mathcal{L}_{\mathrm{tac}}$, regresses the future tactile latent from the predicted wrist representation.

The complete training objective is
\begin{equation}
\mathcal{L}
=\mathcal{L}_{\mathrm{FM}}
+0.1\mathcal{L}_{\mathrm{pred}}
+0.05\mathcal{L}_{\mathrm{align}}
+0.05\mathcal{L}_{\mathrm{tac}}.
\label{eq:total}
\end{equation}
The auxiliary objectives update the world model and shared visual encoder, while the tactile VAE and EMA target remain frozen or stop-gradient. Crucially, the world model, tactile teacher, and auxiliary heads are discarded after training. SeeingTouch-WAM therefore retains exactly the same vision-based inference architecture and computational cost as SeeingTouch.

\section{Experimental Setup}
\label{sec:setup}

\begin{figure*}[t]
\centering
\includegraphics[width=\textwidth]{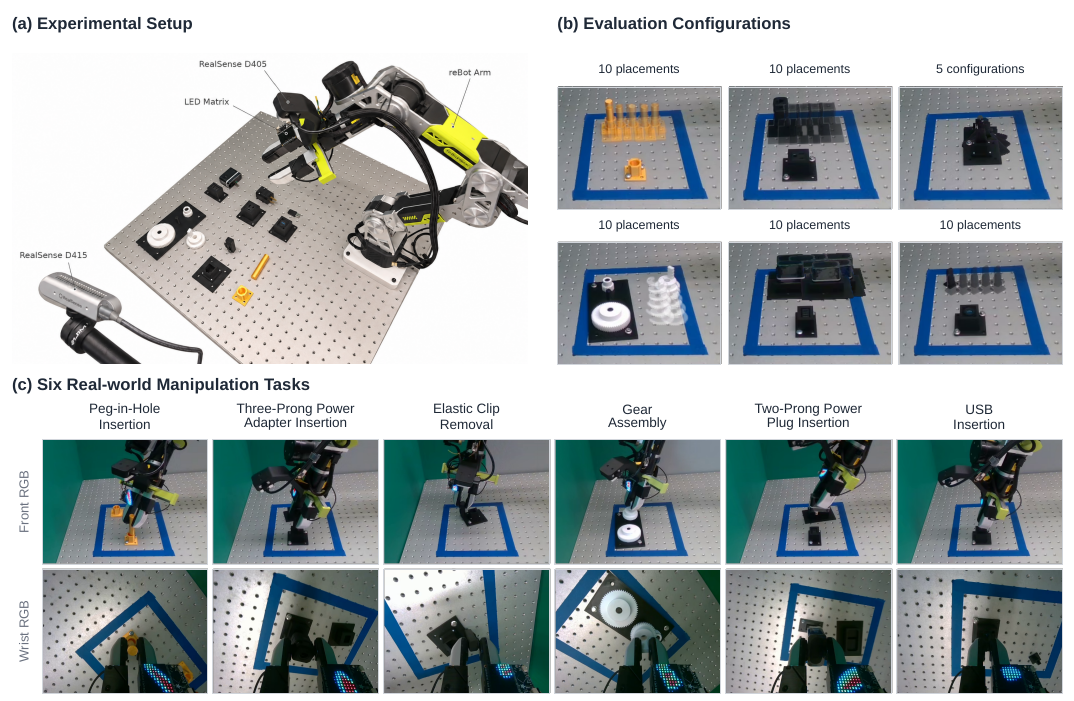}
\caption{
\textbf{Experimental setup and manipulation tasks.}
(a) Robot platform, front and wrist cameras, and
gripper-mounted LED display.
(b) Evaluation placements and configurations for
the six tasks; overlays indicate the tested variations.
(c) Front and wrist RGB observations across all six
tasks with tactile feedback displayed.}
\label{fig:setup}
\end{figure*}

\textbf{Hardware and tasks.} We use a 6-DoF reBot B601 arm with a parallel gripper, an Intel RealSense D415 front camera
and a D405 wrist camera ($640\times480$, 30\,Hz), a DM-Tac visuotactile sensor on one finger, and a $13\times9$ RGB LED
matrix driven by an RP2040 microcontroller in the lower part of the wrist view (Fig.~\ref{fig:setup}a). The six tasks are
\emph{Peg-in-Hole Insertion} (Peg), \emph{Three-Prong Power Adapter Insertion} (Adapter), \emph{Elastic Clip Removal}
(Clip), \emph{Gear Assembly} (Gear), \emph{Two-Prong Power Plug Insertion} (Plug) and \emph{USB Insertion} (USB).

\textbf{Demonstrations.}
We collected 600 teleoperated demonstrations at 30\,Hz, with 100 per task.
Data collection alternated between LED-on and LED-off conditions in blocks of 10 demonstrations to reduce collection-order bias, yielding 50 per condition and task.
Display-based policies use LED-on demonstrations, whereas other policies use independently collected LED-off demonstrations.
We avoid digitally masking LED-on recordings because imperfect masking can introduce visual artifacts and inconsistent observations between training and deployment.
Both conditions follow the same task configurations and object-placement protocol (Fig.~\ref{fig:setup}b).
Five demonstrations per condition are held out for validation, leaving 45 for training.

\textbf{Compared methods.}
All methods share the same visual backbone, policy Transformer, flow-matching head, action horizon, and training protocol, differing primarily in how tactile information is incorporated.
\emph{Vision} uses RGB observations alone. \emph{CNN} augments the visual policy with a  ResNet-18 tactile encoder trained from scratch on deformation maps and their temporal differences.
\emph{T3}~\cite{zhao2024t3}, \emph{Sparsh}~\cite{higuera2024sparsh}, and \emph{AnyTouch2}~\cite{feng2026anytouch2} incorporate pretrained tactile representations, adapted using rank-8 LoRA~\cite{hu2022lora}.
In contrast, \emph{SeeingTouch} conveys tactile feedback through the physical display observed by the RGB cameras, without an explicit tactile encoder.
\emph{SeeingTouch-WAM} further introduces training-time predictive supervision (Sec.~\ref{sec:wam}), while retaining the same deployed architecture.
Both SeeingTouch variants use only 14.9M deployed parameters, compared with an additional 11.6--87.7M parameters for the tactile-encoder baselines (Table~\ref{tab:arch}).

\begin{table}[t]
\centering
\caption{Inference efficiency and contact representation quality.}
\label{tab:arch}
\setlength{\tabcolsep}{3.2pt}
\begin{threeparttable}
\begin{tabular}{lccccc}
\toprule
 & Tactile & Time & Memory & \multicolumn{2}{c}{Fused probe} \\
\cmidrule(lr){5-6}
Method & params (M) & (ms) & (MB) & AUROC & Phase \\
\midrule
Vision & 0 & 8.0 & 95 & 0.81 & 0.57 \\
CNN & 11.6 & 8.9 & 141 & 0.91 & 0.62 \\
T3 & 86.7 & 13.2 & 427 & 0.94 & 0.62 \\
Sparsh & 87.2 & 14.3 & 430 & 0.96 & 0.63 \\
AnyTouch2 & 87.7 & 17.8 & 434 & 0.92 & 0.61 \\
\midrule
\textbf{SeeingTouch} & 0 & 8.1 & 95 & 0.87 & 0.61 \\
\textbf{SeeingTouch-WAM} & 0 & 8.0 & 95 & 0.89 & 0.62 \\
\bottomrule
\end{tabular}
\begin{tablenotes}[flushleft]\footnotesize
\item Gear checkpoints. Tactile params: additional deployed tactile-encoder parameters (M).
Time: inference per action chunk;
memory: peak GPU usage (RTX 5090).
Fused probes: six-task mean contact-presence AUROC and contact-phase balanced accuracy.
\end{tablenotes}
\end{threeparttable}
\end{table}

\textbf{Training.} All policies are trained for 20k steps with AdamW (batch 32, learning rate $10^{-4}$ and $10^{-5}$ for
the visual encoder, 1k warm-up steps and cosine decay) in bfloat16 with seed 0; the checkpoint with the lowest
validation action error is deployed. The tactile VAE is trained for 15k steps on DM-Tac maps of the training episodes.

\textbf{Cross-sensor adapters.}\label{sec:setup_cross} For GelSight Mini, height maps are reconstructed with the vendor's
software, a no-contact reference averaged over 30 start-up frames is subtracted, and a global scale, a dead-band and
clipping are applied. For FlexiTac~\cite{huang2026flexitac}, the raw resistive readings are baseline-subtracted per taxel (median of 60
unloaded frames) and thresholded at 10 counts, scaled linearly, and a $12\times13$ region matching the DM-Tac sensing
area is placed into the canonical map with its orientation confirmed on the display. Each scale is set once by matching
the median peak response of firm presses to that of DM-Tac contacts. All methods receive the same adapted map.

\textbf{Evaluation.} Each method is evaluated for 20 trials per task (840 trials): the fixture is placed at ten distinct
positions, each evaluated twice, or for Clip at five position--orientation configurations, each evaluated four times
(Fig.~\ref{fig:setup}b). A trial succeeds if the part is fully inserted, assembled or removed. Cross-sensor transfer is
evaluated on Gear and Peg with 20 trials per task, method and target sensor (480 trials); Vision, which uses no tactile
sensor, is not included. Two control policies add 80 Gear and Peg trials (Sec.~\ref{sec:control}); in total, the study
comprises 1{,}400 real-world evaluation trials.

\section{Results}
\label{sec:results}

\begin{table*}[t]
\centering
\caption{Real-world success rates (\%) across six contact-rich manipulation tasks.}
\label{tab:main}
\setlength{\tabcolsep}{4.2pt}
\begin{threeparttable}
\begin{tabular}{lcccccccc}
\toprule
 & Peg-in-Hole & Three-Prong Power & Elastic Clip & Gear & Two-Prong Power & USB & & \\
Method & Insertion & Adapter Insertion & Removal & Assembly & Plug Insertion & Insertion & Average [95\% CI] & Params \\
\midrule
Vision & 50 & 20 & 70 & 40 & \underline{40} & 10 & 38.3 [30.8, 46.7] & 14.9 \\
CNN & 45 & \underline{40} & 80 & 55 & 20 & 20 & 43.3 [35.0, 51.7] & 26.5 \\
T3 & 55 & 30 & \underline{85} & 55 & \underline{40} & 25 & 48.3 [40.0, 56.7] & 101.7 \\
Sparsh & 55 & 25 & \underline{85} & 60 & 25 & 5 & 42.5 [35.0, 50.0] & 102.1 \\
AnyTouch2 & 65 & 35 & 60 & \underline{75} & 30 & \underline{30} & 49.2 [40.8, 57.5] & 102.6 \\
\midrule
\textbf{SeeingTouch} & \underline{75} & 30 & 70 & \underline{75} & 30 & \textbf{35} & \underline{52.5} [44.2, 60.8] & 14.9 \\
\textbf{SeeingTouch-WAM} & \textbf{90} & \textbf{50} & \textbf{90} & \textbf{85} & \textbf{70} & 25 & \textbf{68.3} [60.8, 75.0] & 14.9 \\
\bottomrule
\end{tabular}
\begin{tablenotes}[flushleft]\footnotesize
\item 20 trials per method and task. Average: six-task mean with 95\% task-stratified bootstrap CI.
Params: deployed parameters (M).
Bold: best; underline: second best.
\end{tablenotes}
\end{threeparttable}
\end{table*}

\subsection{Learning to See Touch}

\begin{figure*}[t]
\centering
\includegraphics[width=\textwidth]{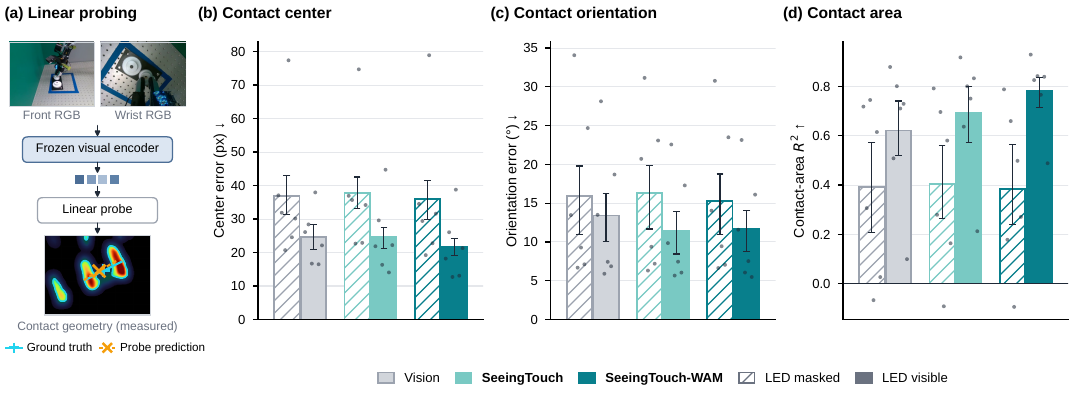}
\caption{
\textbf{Contact geometry decoded from frozen visual features.}
(a) Linear probes estimate contact location, orientation,
and area.
(b--d) Probe performance with the physical display
visible or masked on identical held-out observations.
Bars show six-task means, dots individual tasks, and
error bars 95\% episode-bootstrap confidence intervals.
Lower errors and higher $R^2$ indicate better decoding.}
\label{fig:probe}
\end{figure*}

We first examine whether tactile information displayed in
the physical scene can be recovered from the visual policy's
learned representations. Linear probes trained on frozen
wrist features predict contact location, orientation, and area,
using DM-Tac measurements as ground truth
(Fig.~\ref{fig:probe}a). For SeeingTouch, making the display
visible reduces contact localization error from 37.8 to
24.8\,px and increases contact-area $R^2$ from 0.40 to 0.69.
SeeingTouch-WAM further achieves the lowest localization
error (21.7\,px) and highest area $R^2$ (0.78).

Notably, even the Vision baseline, which was never trained
with the display, shows improved contact decoding when the
display is visible. This suggests that the physical display
provides an interpretable visual representation of touch
that can be accessed by standard visual encoders, while
SeeingTouch-WAM learns features that capture contact
geometry more accurately.

\subsection{Contact-Rich Manipulation Performance}

Across six contact-rich manipulation tasks and 840
real-world trials (Table~\ref{tab:main}), SeeingTouch
achieves 52.5\% average success, compared with 38.3\%
for Vision and 42.5--49.2\% for tactile-encoder baselines.
With predictive learning, SeeingTouch-WAM increases
success to 68.3\%, achieving the best performance on five
of the six tasks. Its improvement over AnyTouch2
(+19.2 percentage points, $p=0.002$) and SeeingTouch
(+15.8 points, $p=0.009$) is supported by task-stratified
Cochran--Mantel--Haenszel tests.

Both SeeingTouch variants deploy the same 14.9M-parameter
vision policy without a dedicated tactile encoder
(Table~\ref{tab:arch}), reducing deployment complexity
relative to pretrained tactile-encoder policies while
maintaining competitive or higher manipulation success.

\begin{figure*}[t]
\centering
\includegraphics[width=\textwidth]{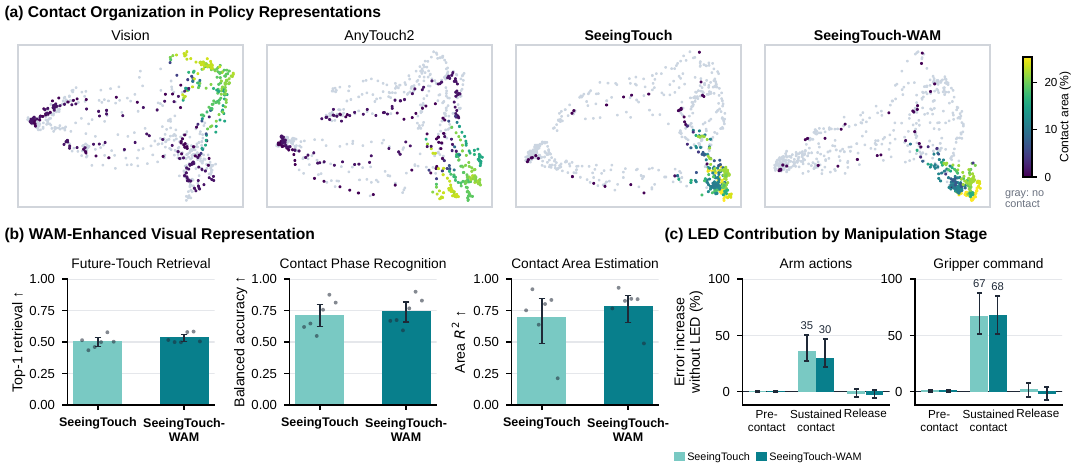}
\caption{
\textbf{Contact-aware representations and action sensitivity.}
(a) PCA of policy features on held-out Gear observations,
colored by contact area (gray: no contact).
(b) Future-touch retrieval, contact-phase recognition,
and contact-area estimation from frozen representations.
(c) Relative increase in offline action-prediction error
when recorded LED signals are replaced by an unlit display,
evaluated across contact stages.
Error bars indicate 95\% confidence intervals.}
\label{fig:repr}
\end{figure*}

To understand how the display influences learned
representations, we visualize the policy features on
held-out Gear observations (Fig.~\ref{fig:repr}a).
Contact observations form more compact regions in the
SeeingTouch feature space, with a visible organization
according to contact area. Linear probes further show
that contact presence is more readily decoded from
SeeingTouch representations than from Vision
(Table~\ref{tab:arch}).

Predictive supervision further strengthens these
contact-related features. On identical held-out
observations, Seeing\-Touch-WAM improves future-tactile
retrieval from 0.498 to 0.530 and contact-area $R^2$
from 0.69 to 0.78 (Fig.~\ref{fig:repr}b).
Future-contact prediction also improves, suggesting
that WAM encourages the encoder to represent upcoming
contact dynamics rather than only the current visual state.

\begin{table}[t]
\centering
\caption{Effect of WAM supervision on visual representations.}
\label{tab:wam}
\setlength{\tabcolsep}{1.5pt}
\begin{threeparttable}
\begin{tabular}{lcccccc}
\toprule
& Vision & ST & ST+P & ST+PA & ST-WAM & V-WAM \\
\midrule
Future contact AUROC $\uparrow$
& .616 & .803 & .837 & .875 & \textbf{.884} & .610 \\

Future touch top-1 $\uparrow$
& .290 & .498 & .497 & .527 & \textbf{.530} & .291 \\

Contact phase acc. $\uparrow$
& .653 & .710 & .720 & .732 & \textbf{.738} & .648 \\

\bottomrule
\end{tabular}
\begin{tablenotes}[flushleft]\footnotesize
\item ST: SeeingTouch; P: visual prediction; A: tactile alignment;
ST-WAM: SeeingTouch-WAM; V-WAM: Vision+WAM. Future contact: 0.33\,s ahead;
contact phase: balanced accuracy. Six-task means on held-out episodes.
\end{tablenotes}
\end{threeparttable}
\end{table}

The loss ablation in Table~\ref{tab:wam} examines
how different auxiliary objectives affect contact-aware
visual representations. Visual prediction improves
future-contact estimation, while adding tactile
alignment yields further gains in future-touch retrieval
and contact-phase recognition. Tactile regression
provides smaller additional improvements, with the
full SeeingTouch-WAM achieving the best performance
across all three metrics. These trends are consistent,
although individual loss contributions are not
statistically significant after multiple-comparison
correction.

We also examine whether the policy responds to the
displayed contact information when predicting actions.
Keeping the policy, scene, and robot state fixed, we
replace only the LED pixels in the wrist image with
recorded unlit-display pixels
(Fig.~\ref{fig:repr}c). Removing the contact signal
has little effect before contact but increases
action-prediction error during sustained contact:
arm error rises by 35\% for SeeingTouch and 30\%
for SeeingTouch-WAM, while gripper-command error
increases by 67\% and 68\%, respectively.
This contact-dependent response indicates that the
policies use the visualized tactile signal when
predicting manipulation actions.

\subsection{Real-World Ablation Studies}
\label{sec:control}

\begin{table}[t]
\centering
\caption{Real-world ablation on Gear and Peg (success rate, \%).}
\label{tab:control}
\setlength{\tabcolsep}{2.4pt}
\begin{threeparttable}
\begin{tabular}{lccccc}
\toprule
 & Touch at & WAM in & & & \\
Method & deployment & training & Gear & Peg & Avg.\ [95\% CI] \\
\midrule
Vision & -- & -- & 40 & 50 & 45.0 [30.0, 60.0] \\
Vision+WAM & -- & \checkmark & 65 & 70 & 67.5 [52.5, 82.5] \\
Digital LED & overlay & -- & 60 & 50 & 55.0 [40.0, 70.0] \\
SeeingTouch & display & -- & 75 & 75 & 75.0 [60.0, 87.5] \\
SeeingTouch-WAM & display & \checkmark & 85 & 90 & 87.5 [77.5, 97.5] \\
\bottomrule
\end{tabular}
\begin{tablenotes}[flushleft]\footnotesize
\item 20 trials per method and task. Average: two-task mean with 95\% bootstrap CI. Comparisons are unpaired.
\end{tablenotes}
\end{threeparttable}
\end{table}

\begin{figure}[t]
\centering
\includegraphics[width=\columnwidth]{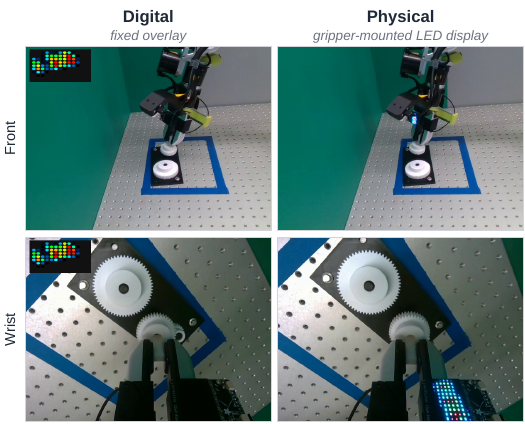}
\caption{
\textbf{Digital versus physical tactile visualization.}
The digital representation is overlaid at a fixed
position in both camera views, whereas the
gripper-mounted display is observed with the
scene's natural perspective and occlusion.
Examples are from Gear Assembly.}

\label{fig:dvp}
\end{figure}

We evaluate two additional policy variants on Gear
Assembly and Peg-in-Hole Insertion to examine the roles
of predictive supervision and tactile visualization
(Table~\ref{tab:control}).

Vision+WAM uses tactile-guided predictive learning
during training but receives only RGB images and robot
state at deployment, without tactile observations or
a physical display. It achieves 67.5\% average success,
compared with 45.0\% for Vision. This result suggests
that training-time tactile supervision can benefit
vision-based control even without direct tactile
feedback at deployment.

Digital LED provides the same tactile color mapping
through a fixed image overlay in both camera views,
rather than a gripper-mounted display
(Fig.~\ref{fig:dvp}). It achieves 55.0\% success,
compared with 75.0\% for SeeingTouch.
SeeingTouch-WAM achieves the highest success rate
at 87.5\% across the two tasks.

These results highlight the complementary roles
of predictive learning and tactile visualization
in the evaluated systems. The physical display
outperforms the fixed digital overlay in this
comparison, although the unpaired trials and
differences in training demonstrations prevent
isolating the causal effect of physical grounding.

\subsection{Zero-Shot Cross-Sensor Generalization}

\begin{table}[t]
\centering
\caption{Zero-shot cross-sensor success rates (\%) on Gear and Peg.}
\label{tab:cross}
\setlength{\tabcolsep}{2.0pt}
\begin{threeparttable}
\begin{tabular}{lccccccc}
\toprule
 & \multicolumn{3}{c}{Gear Assembly} & \multicolumn{3}{c}{Peg-in-Hole} & Zero- \\
\cmidrule(lr){2-4}\cmidrule(lr){5-7}
Method & DM-Tac & GelS. & Flexi. & DM-Tac & GelS. & Flexi. & shot \\
\midrule
CNN & 55 & 25 & 10 & 45 & 35 & 15 & 21.3 \\
T3 & 55 & 15 & 5 & 55 & 5 & 5 & 7.5 \\
Sparsh & 60 & 30 & 10 & 55 & 30 & 10 & 20.0 \\
AnyTouch2 & 75 & 30 & 15 & 65 & 20 & 10 & 18.8 \\
\midrule
\textbf{SeeingTouch} & 75 & 55 & 55 & 75 & \textbf{65} & 50 & 56.3 \\
\textbf{SeeingTouch-WAM} & \textbf{85} & \textbf{70} & \textbf{60} & \textbf{90} & \textbf{65} & \textbf{65} & \textbf{65.0} \\
\bottomrule
\end{tabular}
\begin{tablenotes}[flushleft]\footnotesize
\item 20 trials per method, task, and sensor.
Trained with DM-Tac; evaluated on unseen GelSight Mini
(GelS.) and FlexiTac (Flexi.) without policy fine-tuning.
Zero-shot: mean over four unseen task--sensor conditions. Bold: best.
\end{tablenotes}
\end{threeparttable}
\end{table}

\begin{figure}[t]
\centering
\includegraphics[width=1.0\columnwidth]{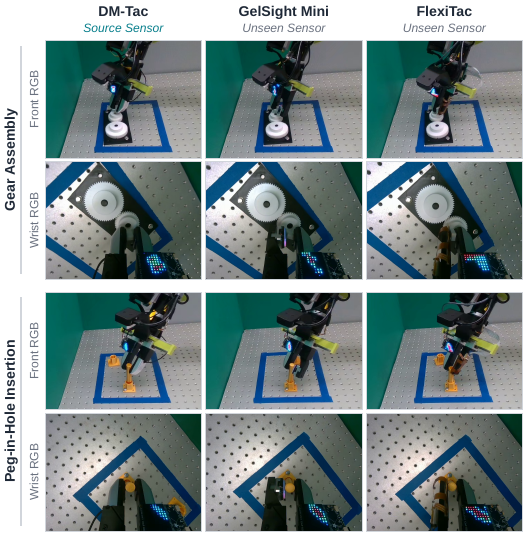}
\caption{
\textbf{Zero-shot cross-sensor deployment of SeeingTouch-WAM.}
Front and wrist observations of completed Gear and Peg
rollouts using DM-Tac, GelSight Mini, and FlexiTac.
Each task-specific policy is deployed across sensors
without fine-tuning.}
\label{fig:cross}
\end{figure}

We investigate whether the same learned policy can
operate with tactile sensors that differ from the
training sensor. Policies trained exclusively with
DM-Tac are deployed on GelSight Mini and FlexiTac
without policy fine-tuning
(Table~\ref{tab:cross}, Fig.~\ref{fig:cross}).

Across Gear and Peg on the two unseen sensors,
SeeingTouch and SeeingTouch-WAM achieve average
success rates of 56.3\% and 65.0\%, respectively,
compared with 7.5--21.3\% for tactile-encoder
baselines. The advantage is consistent across
the evaluated tasks and sensors, with strong
statistical support in the task--sensor-stratified
comparison ($p<10^{-4}$).

By adapting heterogeneous sensor measurements to
a shared physical display, SeeingTouch maintains the
same visual policy across sensors without
sensor-specific policy retraining.

\section{Conclusion}
\label{sec:conclusion}

We presented SeeingTouch, a tactile-to-visual grounding
framework that makes contact information directly
observable through the robot's cameras. By rendering
tactile feedback on a physical gripper-mounted display,
SeeingTouch enables vision-based manipulation without
dedicated tactile encoders or explicit multimodal fusion.
Training-time WAM supervision further improves
manipulation performance, achieving 68.3\% average
success across six contact-rich tasks, while retaining
a lightweight inference architecture. The framework
also achieves 65.0\% average success on two unseen
tactile sensors without policy fine-tuning, demonstrating
its potential for cross-sensor transfer.

\textbf{Limitations and future work.}
The physical-versus-digital controls do not isolate the
causal contribution of physical grounding, and their
unpaired comparisons remain statistically inconclusive.
Future work will explore richer tactile displays
and broader generalization across sensors and tasks.

\bibliographystyle{IEEEtran}
\bibliography{references}

\end{document}